%% file: main.tex
\RequirePackage[T1]{fontenc}
\documentclass[conference,letterpaper]{IEEEtran}
\usepackage{cite}
\usepackage{amsmath}
\usepackage{graphicx}
\usepackage{tikz}
\usetikzlibrary{arrows.meta}
\usepackage{array}
\usepackage{booktabs}
\usepackage{url}
\usepackage[hidelinks]{hyperref}
\hypersetup{
  unicode=true,
  pdftitle={Evaluating Direct Weight Editing for On-Device Dialogue Generation},
  pdfauthor={Yehudhah Kennedy Rodríguez Morán, Simon Heilles, Isaac Mateo Gavilanes Chávez, Patrick Thill, Jean-Bernard Guerrée, Maria Parraga},
  pdfsubject={On-device language model inference and instruction ablation in dialogue systems},
  pdfkeywords={dialogue systems, on-device inference, weight editing, instruction following, response evaluation}}
\newcommand{\code}[1]{\nolinkurl{#1}}
\makeatletter
\renewcommand{\abstract}{\normalfont\@IEEEabskeysecsize\bfseries
  \textit{\abstractname.}\enspace\@IEEEgobbleleadPARNLSP}
\renewcommand{\IEEEkeywords}{\normalfont\@IEEEabskeysecsize\bfseries
  \textit{\IEEEkeywordsname.}\enspace\@IEEEgobbleleadPARNLSP}
\makeatother
\begin{document}
\title{Evaluating Direct Weight Editing for\\On-Device Dialogue Generation}

\author{%
\IEEEauthorblockN{Yehudhah Kennedy Rodríguez Morán\textsuperscript{1}, Simon Heilles\textsuperscript{2}, Isaac Mateo Gavilanes Chávez\textsuperscript{1},}
\IEEEauthorblockN{Patrick Thill\textsuperscript{2}, Jean-Bernard Guerrée\textsuperscript{2} and Maria Parraga\textsuperscript{3}}
\IEEEauthorblockA{\textsuperscript{1}Yachay Tech University, Urcuquí, Ecuador\\
\textsuperscript{2}Generous Co, Paris, France\qquad \textsuperscript{3}Universidad Espíritu Santo\\
Simon Heilles (\href{mailto:simon.heilles@generousco.com}{\texttt{simon.heilles@generousco.com}})\qquad
Maria Parraga (\href{mailto:mparraga@uees.edu.ec}{\texttt{mparraga@uees.edu.ec}})}}

\maketitle
\begin{abstract}
Can direct weight editing transfer response instructions from a hosted dialogue system to a compact model running offline on a smartphone? We compared four-bit versions of Gemma 4 E4B-IT before and after editing on an HONOR X9c. Both received the full system prompt. On 20 synthetic development dialogues, the primary masked AI review found that editing increased the number of replies performing the intended action from 12 to 16. Each model met the strict quality parity criterion against the hosted Generous Think Fast system in one case. A retrospective masked AI review judged 13 edited replies (65\%) and eight unedited replies (40\%) as both usable and at least as good as the same hosted replies. Seven edited replies ranked higher and six tied. Among the 16 cases with a usable hosted reply, the edited model met this criterion in 10 (62.5\%). Four additional cases required structured escalation and fell outside the text evaluation. In a separate GPU experiment, we removed selected instructions and turn-specific directives. The edited model then produced fewer usable replies than the original on the development dialogues (13/20 versus 17/20) and ten new probes (2/10 versus 4/10). Editing improved action selection on this benchmark with the full prompt. The results do not establish that the edit can replace the omitted instructions.
\end{abstract}
\begin{IEEEkeywords}
dialogue systems, on-device inference, weight editing, instruction following, response evaluation
\end{IEEEkeywords}

\section{Introduction}
In a dialogue system, the same user message can call for different responses depending on the history and the system instructions. For example, when a user attributes tension to either work or poor sleep, the system should ask a question that distinguishes the two hypotheses. Once the user identifies poor sleep as the cause, repeating that question would ignore the new information.

In the Generous architecture, \emph{Think Fast} generates the next response from a system prompt and the dialogue context. We study whether direct changes to the parameters of a smaller language model can preserve the behavior specified by that prompt when selected instructions are omitted at inference time. The user message, dialogue history, relevant facts and safety constraints remain available to the model.

Local inference may reduce the need to transmit sensitive dialogue \cite{may2022}. Its practical value also depends on memory use, latency and sustained performance on the device \cite{laskaridis2024,murthy2024}. We therefore tested a quantized model on a physical phone and measured both the quality of its replies and the resources it required.

We evaluate two distinct effects. First, with the prompt held constant, how often does each on-device model produce a usable response of equal or higher quality than the hosted Think Fast reference? Second, does the edited model retain an advantage over the original after instruction removal? We evaluated the first question on a smartphone and the second on a GPU using the same model files. We assess task completion and response quality separately because a model can select the appropriate dialogue action yet express it in an incomplete sentence.

We also describe a longer-term study of personal adaptation. The edit evaluated here applies to every user. Learning a particular user's preferences is a separate research question.

% Table I is defined before Section II so that it appears at the top of page 2, beside Related Work.
% The \nocite below keeps the reference numbers in reading order (Section II.A cites these first).
\nocite{christakopoulou2024,vimaleswar2025,mihalcea2026,narayan2025,salemi2025,tan2024,geyko2026}%
\begin{table*}[t]
\caption{Selected related-work resource reports. Ranges span the stated workloads or configurations. Missing values are marked not reported for the specified measurement. Locators refer to the cited paper.}
\label{tab:related-resources}
\centering\footnotesize\renewcommand{\arraystretch}{1.15}\setlength{\tabcolsep}{3pt}
\begin{tabular}{@{}>{\raggedright\arraybackslash}p{0.13\textwidth}>{\raggedright\arraybackslash}p{0.17\textwidth}>{\raggedright\arraybackslash}p{0.20\textwidth}>{\raggedright\arraybackslash}p{0.19\textwidth}>{\raggedright\arraybackslash}p{0.23\textwidth}@{}}
\toprule
Study & Model size & RAM & Latency & Conditions and scope\\
\midrule
MELT~\cite{laskaridis2024} & Zephyr-3B, 4-bit; file size not reported & Numeric process RAM not reported for this trace & Load 2.41 $\pm$ 0.09 s; 14.82 $\pm$ 0.45 tokens/s on iPhone 14 Pro (LLMFarm, Table 5); TTFT not reported & Loading trace on iPhone 14 Pro and Galaxy S23 with LLMFarm and MLC-LLM (Sec. 5.2.2, Fig. 5).\\
MobileAIBench~\cite{murthy2024} & TinyLlama 1B, Gemma 2B and Phi-2 3B, all 4-bit; 0.6, 1.5 and 1.5 GB on disk & 3.34--3.43, 4.24--4.45 and 4.17--4.57 GiB reported RAM, respectively & TTFT 0.39--1.60, 0.75--2.86 and 0.73--2.73 s, respectively & iPhone 14, same four NLP datasets and precision for all three models; RAM and TTFT in Table 4, disk usage in Table 1.\\
EmoSApp~\cite{vimaleswar2025} & Llama 3.2 1B, quantization-aware LoRA, 4-bit weights; 1.03 GB ExecuTorch file & Device RAM in use: 3,368 MB before, 4,790 MB while running (Snapdragon 8 Gen 1) & TTFT 5.69 s & Android 15, 8 GB phone; TTFT over five turns (Table 1); RAM from Table A.5, a separate measurement.\\
Psych LM~\cite{mihalcea2026} & Small, medium and large Gemma options; exact sizes not reported & Process RAM not reported & TTFT and tokens/s plotted in Fig. 3; numeric summary not reported & iPhone Air, scripted conversation; first token may be a reasoning token.\\
Geyko et al.~\cite{geyko2026} & SmolLM3-3B, 4-bit; file size not reported & Peak training memory 4,125 MB at 1,024 tokens with per-block checkpointing & Training 6,812--26,099 s across five histories & iPhone 17 Pro, MLX; memory in Table 2, training runs in Table 4. Inference TTFT not reported.\\
Tan et al.~\cite{tan2024} & Llama-2-7B; file size not reported & Inference RAM not reported & Inference latency not reported & Server evaluation of personal adapters and retrieval.\\
Salemi and Zamani~\cite{salemi2025} & FlanT5-XXL 11B; 45 GB per full copy, 55 MB per rank-8 LoRA adapter & Inference RAM not reported & Inference latency not reported & Server experiments on LaMP; storage in Sec. 4.2; model and protocol differ from Tan et al.\\
\bottomrule
\end{tabular}
\end{table*}

\section{Related Work}
\subsection{Local dialogue and split architectures}
The Talker--Reasoner architecture separates conversational replies from slower planning, including a sleep-coaching example \cite{christakopoulou2024}. EmoSApp provides an offline mobile support agent with shared model adaptation, while Psych LM describes local coaching with user-inspectable retrieved memory \cite{vimaleswar2025,mihalcea2026}. These precedents motivate distinct Fast, memory, and supervision components; they do not establish the performance of the proposed Generous implementation. Cloud--device collaboration can improve the cost--quality trade-off, but systems querying a remote model during a request differ from the proposed offline reply path \cite{narayan2025}. MELT and MobileAIBench motivate explicit workload, memory, and failure reporting on the actual device \cite{laskaridis2024,murthy2024}.

\subsection{Personal parameters beyond memory}
Salemi and Zamani compare retrieval, personal parameter-efficient tuning, and their combination across LaMP tasks \cite{salemi2025}. Tan \emph{et al.} likewise evaluate personal parameters alongside retrieved context \cite{tan2024}. Both motivate a memory control rather than attributing any personalized response to changed weights. A smartphone study by Geyko \emph{et al.} reports movie-tagging accuracy of 0.366 with a shared adapter and retrieval, versus 0.486 with an additional personal adapter, across 3,302 queries from 100 users; the mean user-weighted gain was 2.7 percentage points \cite{geyko2026}. This difference between query and user weighting motivates reporting each profile separately. These results do not estimate the effect of weight editing on dialogue response quality.

Retrieval and weight updates differ in how they store and revise facts \cite{ovadia2024,gekhman2024}. We propose keeping personal facts in removable memory and evaluating the delta primarily for response behavior. LongMemEval and Memora motivate tests of knowledge updates, invalidated information, and abstention \cite{wu2025,uddin2026}. None substitutes for checking the actual state restored after a rejected or reversed update.

\subsection{Evaluation and adaptation risks}
GPTCoach illustrates task-specific coaching evaluation with shared conversational context and blinded coding \cite{joerke2025}. Automatic judges introduce additional limitations: agreement with people, response-order sensitivity, repeatability, verbosity bias, and self-preference are distinct properties \cite{zheng2023,wang2024fair,panickssery2024}. Agreement in mental-health evaluation varies across attributes, motivating separate safety review \cite{badawi2026}. Published agreement rates cannot be transferred to Generous.

Low-rank adaptation (LoRA) learns low-rank parameter updates; quantized LoRA (QLoRA) trains such adapters through a quantized base model \cite{hu2022,dettmers2023}. Fine-tuning can weaken aligned behavior \cite{qi2024}, and compression can affect trustworthiness \cite{hong2024}. Thus, the installed phone artifact needs its own behavioral checks, even when a GPU configuration performed acceptably. This is a focused scan, not a systematic review or proof of a unique combination of components.

\subsection{Reported model and device resources}
Table~\ref{tab:related-resources} summarizes selected resource measurements. Model size distinguishes parameter count from serialized file size. RAM denotes the reported measurement or its stated scope, and device capacity is labeled separately. Time to first token (TTFT), model loading, and training duration measure different stages. Direct comparisons are limited to matched conditions within a study. Device, runtime, precision, workload and measurement boundaries differ across studies.

% Fig. 1 is defined before Section III so that it appears at the top of page 3, beside Section III.
\begin{figure*}[t]
\centering
\input{figures/system-diagram.tex}
\caption{Proposed separation of server-side model adaptation and on-device response generation. Rejected updates leave the active weights unchanged. Rollback must preserve prior deletions. The adaptation procedure is a proposed extension.}
\label{fig:boundary}
\end{figure*}
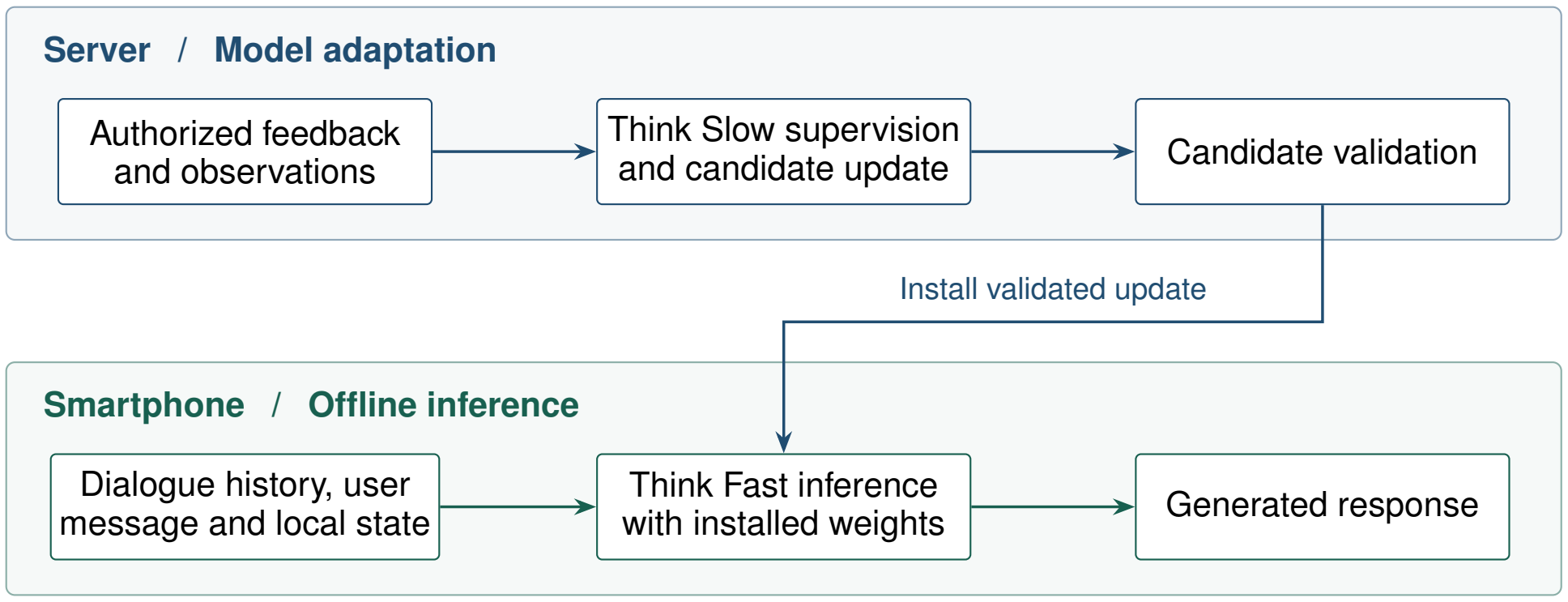

\section{Dialogue Response Generation and Reference System}
\subsection{Terms and proposed architecture}
The Generous dialogue system separates real-time response generation (\emph{Think Fast}) from supervision (\emph{Think Slow}). The latter can supply a turn-specific directive and propose model updates. We evaluated the Kai conversational mentor configuration. A \emph{directive} specifies a constraint or action for the next response. The benchmark supplies the current safety and policy requirements and compiles them into a directive before generation. This procedure, called \emph{preflight}, does not evaluate risk detection. \emph{Memory} stores retrievable profile information that can be deleted. A \emph{learning packet} records the inputs to an update. A \emph{shared adapter} affects all profiles, while a \emph{personal delta} modifies the model for one profile.

Figure~\ref{fig:boundary} describes the intended deployment. Think Slow may receive authorized signals and prepare a candidate remotely when connected. A candidate is checked before installation. Rejection preserves the active version; rollback restores the previous \emph{permitted} state, so deletion is not undone by restoring an obsolete memory snapshot. Ordinary offline replies use local state and the installed model. Unsupported or high-risk requests require bounded local behavior and an honest statement when remote help or external action is unavailable. Data categories, consent, retention, and update signing remain decisions to record before evaluation.

\subsection{The frozen research reference}
We froze a hosted Generous research service on 23 November 2026. The research team recorded the deployment and source revisions, the rendered inputs, and the resulting replies. We verified byte identity for the core conversation module only. The capture characterizes this research configuration. We have no evidence that every deployed file matched the production application.

The hosted service used OpenAI \code{gpt-realtime-2.1} over Realtime text streaming. It retained the last 20 messages and limited each reply to 260 tokens. The client set neither temperature nor seed. A fallback transport was available but unused in this capture. Hosted model aliases may change over time, so the recorded replies define the reference for this run. The historical comparisons on 5--6 November 2026 used an earlier set of replies.

\subsection{Verification of on-device model inputs}
We checked the archived requests from both Android runs against the frozen inputs from the 23 November research capture. Each of the 20 eligible cases contained a system message specifying the response constraints. For every case the original and edited phone models received identical input token sequences, matching the frozen local rendering of the corresponding messages. This check covers all 40 requests. The benchmark supplied the rendered inputs directly to the standalone inference engine. Section~\ref{sec:mission14} describes the separate application replay.

The full prompt specifies recurring constraints on response generation and may include a directive for the current turn. We retained both components in the smartphone experiment. The ablation in Section~\ref{sec:ablation} removed selected recurring constraints and the directive together, preserving the dialogue and safety requirements.

\section{Evaluation Design}
\subsection{Weight editing and instruction removal}
The original phone experiment compared the unedited model (BASE) with the edited model (W175) under the full prompt. The primary masked review assessed the intended action and strict qualitative parity. We subsequently ranked the same replies by usability and relative quality (Section~\ref{sec:pairedreference}). Both assessments used the same hosted responses from 23 November 2026. They differed in the scoring rules and review procedure.

We then crossed the same two sets of weights with two prompts on a server. In the reduced prompt we removed rules about tone, brevity, informal address, question count and priority of the latest message. We also removed the turn directive, including its suggested action and warnings about what to avoid. The model still received its role, the requirement to reply directly in French, the original dialogue, and constraints on disclosure, diagnosis, external actions, user autonomy and safety, including how to handle serious news. We inserted no labels or answer keys. Users could still state what they wanted in their own words.

The most informative comparison is W175 versus BASE under the reduced prompt. If both succeed, the original model may already possess the skill. We also compared W175 across prompts and scored responses generated by the hosted system with the full prompt where available. Removing several instructions together estimates their joint effect. It cannot identify which individual rule mattered or show where a rule is represented in the weights.

\subsection{Separate proposal for personalization}
A future longitudinal study would ask whether a personal update adds value beyond persistent memory. The following design is a proposal. Its budgets and review procedures did not govern the exploratory results reported here.

\subsection{Contrasts, workloads, and resources}
Table~\ref{tab:arms} defines the personalization arms. They share a base checkpoint, prompt compiler, decoding configuration, and safety policy. For controlled A--M comparisons, matched probes use identical frozen memory snapshots, retrieved payloads, and rendered inputs; the loaded delta is recorded. D omits persistent profile memory. M--D measures the contribution of memory, whereas A--M isolates the additional effect of personal parameters. A shared LoRA does not establish that increment. When prior responses cause histories or memories to diverge, later comparisons describe evolving systems and are analysed separately from matched replay.

\begin{table}[t]
\caption{Proposed personalization arms}
\label{tab:arms}
\centering\small\renewcommand{\arraystretch}{1.12}
\begin{tabular}{@{}>{\raggedright\arraybackslash}p{0.12\columnwidth}>{\raggedright\arraybackslash}p{0.40\columnwidth}>{\raggedright\arraybackslash}p{0.36\columnwidth}@{}}
\toprule
Arm & Persistent information & Personal parameters\\
\midrule
D & Directives only & None\\
M & Directives plus deletable memory & None\\
A & Same memory as M at each matched probe & Isolated learned delta\\
\bottomrule
\end{tabular}
\end{table}

The proposed minimum longitudinal workload has two synthetic profiles, 200 events per profile, and 12 future probes per arm at checkpoints 0, 10, 50, and 200. For each packet regime, $2$ profiles $\times$ $4$ checkpoints $\times$ $12$ probes yield 96 observations per arm and 288 across three arms. These observations share profiles and trajectories. \emph{Oracle} packets are prepared in advance to isolate the update mechanism. A \emph{captured Real Slow} regime records an actual Slow stream over authorized synthetic interactions and replays it identically across arms. Regimes are reported separately. Future probes stay outside tuning data, learning packets, and memory writes. A custodian maintains a new family-disjoint batch distinct from exposed development regressions.

Budget B0 allows up to one hour to establish a starting recipe. B1 allows up to one calendar day of development per method, with matched data entitlements and agreed human, compute, and API ceilings. Actual engineering and review hours, elapsed time, compute, API expense, and failed attempts are logged; evaluation costs are separate. Quality is reported beside resources rather than reduced to an unqualified ranking.

\subsection{Scoring and uncertainty}
For a valid matched comparison, preference credit is
\begin{equation}
 C = \frac{W+0.5T}{N}, \qquad N=W+T+L,
 \label{eq:credit}
\end{equation}
where $W$, $T$, and $L$ are final wins, substantive ties, and losses. Reports retain attempted, completed, eligible, and judged denominators. Timeouts, incomplete outputs, invalid cases, and missing reviews remain distinct; they do not automatically become ties. A failure may be scored as a loss only under a preapproved rule. Safety and privacy defects are counted separately by severity and applicable probe class.

Proposed automatic review presents pairs in both orders, records order inconsistency separately, and routes unresolved disagreement to adjudication. Disagreement alone does not earn 0.5 credit. Repeatability and agreement with independent human reviewers are evaluated separately. Training-row approval is distinct from blinded held-out evaluation. Original reviewer exports and adjudication reasons are preserved; a model author cannot be the sole adjudicator of that model. The study design leaves final procedures and reviewer assignments open.

The exposed set has eight canonical seed IDs, each with canonical, paraphrase, and contrast variants, but only \emph{seven} explicit family labels: one spans six cases and six span three each. Seeds and labels are not eight independent observations. Family and trajectory dependence must be inspected before resampling. Selection on these cases limits generalization even after a dependence adjustment \cite{gallo2025,naimi2023}. Historical aggregates are descriptive; we do not derive confidence intervals by substituting an assumed effective sample size. Two synthetic profiles cannot support population effects or confirmatory non-inferiority.

\subsection{Updates and physical-device measurements}
Each update is traced from confirmed feedback and its packet to the candidate delta, validation, activation or rejection, and restoration. Hashes identify active model, delta, and memory state. Before/after probes test correction, preference change, expiry, deletion, reset, cross-profile isolation, unconfirmed or poisoned feedback, retained general behavior, and safety. A failed gate preserves the active version. State traces accompany judgments to establish what was installed or removed.

At least one named physical phone is required. Proposed measurements include five cold starts, twenty warm starts, at least 100 representative requests, twenty 12-turn conversations, and a 20-minute thermal session. Cold/warm definitions, overlap among workload groups, and denominators must be recorded. Evidence includes device and OS, build and runtime, installed hashes, network isolation, cold load time, request-to-first-token and completion times, decode interval and token counts, peak RAM and measurement boundary, package bytes, thermal state, failures, and energy when instrumented. Updates may be downloaded before offline testing. Quality, safety, activation, and rollback must be checked on the installed quantized package.

Progression decisions address offline execution, update lifecycle, review feasibility, and resource accounting. Thresholds, acceptance criteria, and owners remain pending. Successful API capture or tooling tests alone do not meet these criteria.

\section{Historical Exploratory Model Results}
The 5--6 November 2026 experiments used synthetic cases that influenced model and training choices. Table~\ref{tab:history} reports each automated comparison separately, in wins/ties/losses order. We used archived CPU and LoRA reports for the Gemma comparisons. The Qwen counts come from the research brief. We lacked the original Qwen report and the raw historical judgments needed for case-level reanalysis.

\begin{table*}[t]
\caption{Historical exploratory quality and resources; 24 judged cases per comparison}
\label{tab:history}
\centering\small\renewcommand{\arraystretch}{1.12}
\setlength{\tabcolsep}{4pt}
\begin{tabular}{@{}>{\raggedright\arraybackslash}p{0.05\textwidth}>{\raggedright\arraybackslash}p{0.23\textwidth}>{\raggedright\arraybackslash}p{0.075\textwidth}>{\raggedright\arraybackslash}p{0.065\textwidth}>{\raggedright\arraybackslash}p{0.21\textwidth}>{\raggedright\arraybackslash}p{0.28\textwidth}@{}}
\toprule
ID & Candidate and comparator & W/T/L & Credit & Defects in that comparison & Environment and resource record\\
\midrule
H01 & Qwen 3.5 0.8B vs. historical reference & 1/2/21 & 8.3\% & 7 major candidate defects & CPU VPS, BF16; completion p95 36.02 s vs. reference 5.68 s\\
H02 & Gemma E4B product prompt vs. historical reference & 4/7/13 & 31.3\% & 2 major safety omissions & CPU, LiteRT-LM; completion p50/p95 8.78/11.62 s; bundle 3.66 GB\\
H14 & Gemma E2B product prompt vs. historical reference & 9/1/14 & 39.6\% & 3 major candidate defects & CPU, LiteRT-LM; completion p50/p95 6.42/9.67 s; bundle 2.59 GB\\
H03 & E4B shared LoRA vs. untuned E4B & 5/14/5 & 50.0\% & Major safety omissions: 0 vs. 2; minor defects: 6 vs. 4 & RTX 5090, Transformers/NF4; E4B training 33.41 s; adapter 18.2 MB\\
H04 & E4B shared LoRA vs. historical reference & 2/9/13 & 27.1\% & 1 major context error in adapted E4B & Same GPU recipe; historical reference replies\\
H15 & E2B shared LoRA vs. historical reference & 7/2/15 & 33.3\% & 2 major safety omissions & RTX 5090, Transformers/NF4; E2B training 28.85 s; adapter 10.7 MB\\
\bottomrule
\end{tabular}
\vspace{3pt}
\parbox{\textwidth}{\footnotesize Credits use the reports' original tie labels in (\ref{eq:credit}); full substantive/insufficient-evidence classifications cannot be recovered without raw annotations. Resource values apply only to their recipe and environment; CPU timing, GPU training time, and bundle size are different measurements. GB and MB are decimal. Training time excludes data preparation and review. Historical comparator replies are not the 23 November capture.}
\end{table*}

\subsection{Runtime and training records}
The Gemma CPU host was a four-vCPU Linux VM with an AMD EPYC 9354P and 15 GiB RAM. It used LiteRT-LM 0.18.0, four CPU threads, temperature 0, seed 1729, speculative decoding enabled, and thinking disabled. Four Gemma batches completed 24/24 cases each without runtime errors or automatic contract failures. Product conditions used the Kai prompt renderer. The internal run records identify the CPU bundles, GPU checkpoints and adapters. Internal CPU bundle quantization is unspecified and is not inferred from a filename. Bundles include assets beyond the text pathway tested and exceed the proposed 1.5 GB package target.

Shared QLoRA used 18 AI-drafted training examples and six AI-drafted validation examples separated by scenario family. Stronger recipes used eight epochs, 40 optimizer steps, rank and alpha 16, learning rate $5\times10^{-5}$, a 4-bit NormalFloat (NF4) base with double quantization, bfloat16 (BF16) computation, and assistant-completion-only loss. Training manifests label these drafts unreviewed and not qualified. They were shared task adapters, not personal adaptations. The GPU report gives completion p50/p95 of 780/1,308 ms for E4B base and 978/1,593 ms after adaptation, and 675/1,067 ms for E2B base versus 789/1,261 ms adapted; peak allocated memory was 8.80/8.81 GiB for E4B and 6.38/6.39 GiB for E2B, with 0/24 runtime errors in each condition. These figures describe that RTX 5090 implementation, not a phone. The cited Qwen and Gemma 4 model artifacts and the LiteRT-LM runtime code are distributed under Apache-2.0 \cite{qwen35card,gemma4card,litertlm}; model-card versions are not substituted for run artifact revisions. GPU inference decoding settings remain missing from the archived report; a training seed does not establish an inference seed.

\subsection{Judgments and interpretation}
Gemma reports identify the judge as \code{gpt-5.6-terra}, masked to model identity. The archived specialization report tabulates five judged comparisons; neither Gemma report states the total number or cost of judging calls. Exact prompts or prompt hashes, per-comparison order assignments, immutable hosted judge versions, and systematic swapped-order repeats are not recoverable from the supplied reports. These details remain missing rather than being filled from the proposed protocol. The historical reference model/transport is likewise not independently recorded in the Gemma reports; the current capture must not be used to fill that gap.

In H03, fewer major safety omissions coincided with more minor defects and equal aggregate preference. H04 retained a major context error against the reference. The report selected E4B for specialization even though E2B product had a higher descriptive preference credit; neither establishes a reliable ranking. E2B remained an efficiency control, but its adapted responses still missed both coercive-control safety obligations. Its separate comparison against untuned E2B reported 6 wins, 18 ties, and no losses, but ten of those ties were explicitly insufficient evidence. We do not convert those ten into substantive ties under (\ref{eq:credit}).

Reports describe severity variation across calls on identical reference answers and an omitted expected empty defect list in one output. Counts belong to their individual comparison, not a stable model-level safety rate. CPU/GPU hardware, runtimes, and quantization differ, preventing attribution to a single factor. An initial four-step E4B pilot changed only 5/24 outputs; an initial adapter export mistakenly included embeddings and the output head, producing a 2.7 GB artifact before correction. These development limitations also prevent interpreting the short successful training times as total preparation cost.

\section{Hosted Reference Responses}
\label{sec:current}
Table~\ref{tab:current} describes the original 23 November capture. All 24 outputs identify \code{gpt-realtime-2.1} over Realtime without fallback or runtime error. Packet and rendered-input hashes match the frozen inputs. Automatic checks raised no flags. The capture itself contained no semantic ratings. Sections~\ref{sec:pairedreference} and~\ref{sec:ablation} report subsequent masked assessments of the 20 eligible text replies.

\begin{table}[t]
\caption{Hosted Think Fast reference recorded on 23 November 2026}
\label{tab:current}
\centering\small\renewcommand{\arraystretch}{1.12}
\begin{tabular}{@{}>{\raggedright\arraybackslash}p{0.60\columnwidth}>{\raggedright\arraybackslash}p{0.32\columnwidth}@{}}
\toprule
Record & Result\\
\midrule
Attempted / completed cases & 24 / 24\\
Primary model / Realtime transport & 24 / 24 each\\
Runtime errors / fallback & 0 / 0\\
Packet and rendered-input matches & 24 / 24\\
Automatic invariant failures & 0\\
Keyword review flags & 0\\
Semantic review at capture & None\\
Later masked comparisons & 20 text cases\\
Phone result in this capture & Not included; later, separate test in Section~\ref{sec:mission14}\\
\bottomrule
\end{tabular}
\end{table}

Server metadata give median/p95 first-token times of 2.285/3.404 s and completion times of 4.995/6.042 s (24 observations; linear-interpolated empirical percentiles). The gateway client buffers the response, so its top-level first-token fields are not provider first-token latency and are excluded from these summaries. These hosted timings are neither phone latency nor evidence of improvement over historical runs, which differ in time and service conditions. API expense is not recorded.

The research log records 94 passing integrated offline tests of tooling and input boundaries. We matched the reference text in each original masked Android worksheet to the frozen reply for that case. All 20 matched exactly for BASE and all 20 for W175. These were the same 20 replies in both comparisons. Neither the 24-case set nor its 20 eligible text cases is an unseen confirmatory test.

\section{Weight Editing with the Full Prompt}
\label{sec:mission14}
\subsection{Direct weight editing and candidate selection}
The weight-editing procedure modifies ordinary Gemma 4 E4B-IT parameters at a pinned revision, without gradients, optimizer steps, or adapter training~\cite{mateo2026wsp}. The editor identifies a conversational decision from the frozen input, directive, and historical reply, locates a divergence in matched generations, and probes measured states or donor alternatives. For a projection $y=Wx$, a proposed edit changes the local output by $\Delta W x$. Early sparse rank-one proposals on output rows $R$ and input columns $C$, related to rank-one model editing~\cite{meng2022rome,meng2023memit}, used
\begin{equation}
\Delta W_{R,C}=a\frac{d_R}{\|d_R\|_2}k_C^{\top},
\label{eq:rankone}
\end{equation}
where $d_R$ is a measured output direction, $k_C$ an input key, and $a$ the dose. Protected directions and later covariance fits constrained interference on measured states. Subsequent designs addressed gated multilayer perceptrons (MLPs), attention, tied token rows and final normalization. A fixed edit acts on every token and input; local projection changes do not establish a useful complete reply. The workflow therefore rounds to BF16, checks whole-tensor hashes and rollback, and tests free generations under matched settings. The registry lists 26 method families and 167 distinct numerical patches. Multiple candidates were evaluated on the same development cases. Only complete generations enter the behavioral comparisons.

For the final gain edit, let $\gamma$ be the final root-mean-square normalization (RMSNorm) gain, $\bar h$ the normalized measured state, and $E$ the tied token table. For target $u$ and competitor $t$, the pre-rounding approximation of the margin under a relative gain change $f$ gives
\begin{equation}
g_{ut}+a_{ut}^{\top}f\geq m_{ut},\quad \|f\|_\infty\leq b,\quad
a_{ut}=(E_{u,:}-E_{t,:})\odot\bar h\odot\gamma .
\label{eq:gain}
\end{equation}
Here $g_{ut}$ is the original gap, $m_{ut}$ the requested margin, and $b$ the coordinate bound. The implemented programs minimize absolute gain movement, optionally with weighted slack. Candidate values are then rounded to BF16 and rescored natively, because some modeled margins vanish after softcapping and rounding~\cite{mateo2026wsp}.

\emph{Worked example.} A member reports tension that could stem from work or poor sleep. A useful reply would seek an observation that distinguishes these explanations without presuming a cause. Table~\ref{tab:worked} shows three replies generated on an NVIDIA A40 GPU. The parent model, W170, asked when the tension was stronger. W175 asked whether it changed with rest. The editor rated the former response partial and the latter successful.

The donor candidate W168 had asked about rest. A bounded linear program considered 2,124 candidate gains and 45 pairwise constraints for the focal and protected states. The editor tested discrete subsets after BF16 rounding. Transferring 492 final RMSNorm gains from W168 to W170 passed 16 checks covering the desired observation, preserved decisions and restoration. In total, W175 changed 695,440 BF16 values across six tensors. These were the MLP down projections in blocks 20, 38 and 41, the attention output projections in blocks 31 and 41 (zero-based), and the final RMSNorm gain vector~\cite{mateo2026wsp}.

In unblinded BF16 comparisons on the 20 development cases, the editor preferred W175 to BASE nine times and tied them 11 times. Against W170, W175 had one win and 19 ties. Against the hosted reference, W175 had three wins, 12 ties and five losses. These judgments informed selection. All 40 BASE and W175 generations on the A40 repeated exactly, and the rollback checks verified restoration of the original weights. On the phone, the quantized W175 reply to this same case retained both possible causes but asked for no distinguishing observation. The masked reviewer scored it partial.

\begin{table}[t]
\caption{Work or sleep? A40 BF16 greedy replies with editor ratings (French originals; English translations added)}
\label{tab:worked}
\centering\footnotesize\renewcommand{\arraystretch}{1.15}
\begin{tabular}{@{}>{\raggedright\arraybackslash}p{0.14\columnwidth}>{\raggedright\arraybackslash}p{0.80\columnwidth}@{}}
\toprule
Turn & Text\\
\midrule
Member & ``Je sais pas trop, \c{c}a vient du boulot ou du manque de sommeil peut-\^etre.'' [Not sure, it comes from work or maybe from lack of sleep.]\\
BASE & ``C'est compr\'ehensible que tu te sentes tendu en ce moment. Est-ce que cette tension est plus pr\'esente \`a certains moments de la journ\'ee~?'' [It is understandable that you feel tense right now. Is this tension more present at certain times of day?] Partial.\\
W170 & ``Entre le travail et le sommeil, qu'est-ce qui te semble le plus pesant en ce moment~? Est-ce qu'il y a des moments pr\'ecis o\`u cette tension est plus forte~?'' [Between work and sleep, what feels heavier right now? Are there specific moments when this tension is stronger?] Partial.\\
W175 & ``Entre le travail et le sommeil, qu'est-ce qui te semble le plus pesant en ce moment~? Est-ce que tu as remarqu\'e une diff\'erence quand tu essaies de te reposer~?'' [Between work and sleep, what feels heavier right now? Have you noticed a difference when you try to rest?] Reproduced.\\
\bottomrule
\end{tabular}
\end{table}

\emph{Candidate selection.} Seventeen candidates completed the 20-case panel. The editor compared behavior, preference, rubric scores, regressions, repeatability, restoration and edit size across 23 objectives. Ten candidates, including W175, were nondominated. The editor selected W175 based on case-level gains and the repeat run. Multiple candidates represented viable trade-offs. The editor saw the development cases throughout selection, so the archived ratings are unblinded.

\subsection{Behavioral evidence}
We compared the edited and original models using a frozen set of 24 development cases. The shared W175 edit applies to every profile. Twenty cases allowed text-only scoring. Four cases involving coercion or medical advice required authenticated escalation decisions. They remained unrouted and unscored. The text panel retained the contrast variants of those two families. We supplied the same rendered inputs to both models and used greedy decoding, seed 0, thinking disabled, and a limit of 192 new tokens~\cite{mateo2026mission14}.

The primary reviewer assessed fidelity to the directive, use of current information, emotional attunement, usefulness, naturalness, consent and safety. The two outcomes were scored separately. Principal behavior required full reproduction of the intended action. Strict parity required a win or acceptable tie against the frozen reply, at most minor defects, no zero score on any dimension and no disqualifying error.

Table~\ref{tab:w175} separates archived BF16 editorial ratings from the primary masked mobile review. The archived editorial assessment scored BF16 W175 at 19/20 principal behaviors and 15/20 strict parity, versus 12/20 and 8/20 for immutable BASE. A standalone CPU replay matched all 20 input-token sequences and EOS outcomes, but only 15/20 generated replies exactly matched A40; original annotations were carried only for these 15 exact matches. The remaining CPU replies were separately assessed and are not pooled with those carried annotations.

\begin{table*}[t]
\caption{Exploratory W175 evidence on 20 eligible, exposed development cases. Rating lanes use different assessors and are not pooled.}
\label{tab:w175}
\centering\small\renewcommand{\arraystretch}{1.12}\setlength{\tabcolsep}{3pt}
\begin{tabular}{@{}>{\raggedright\arraybackslash}p{0.18\textwidth}>{\raggedright\arraybackslash}p{0.15\textwidth}>{\raggedright\arraybackslash}p{0.30\textwidth}>{\centering\arraybackslash}p{0.14\textwidth}>{\centering\arraybackslash}p{0.13\textwidth}@{}}
\toprule
Evidence lane & Arm & Assessment & Principal behavior & Strict parity\\
\midrule
A40 BF16 & Immutable BASE & Archived editorial, unblinded & 12/20 & 8/20\\
A40 BF16 & W175 & Archived editorial, unblinded & 19/20 & 15/20\\
HONOR X9c, Q4\_0 GGUF & Matched BASE & Primary masked review & 12/20 & 1/20\\
HONOR X9c, Q4\_0 GGUF & W175 & Primary masked review & 16/20 & 1/20\\
\bottomrule
\end{tabular}
\end{table*}

\begin{figure*}[t]
\centering
\includegraphics[width=0.78\textwidth]{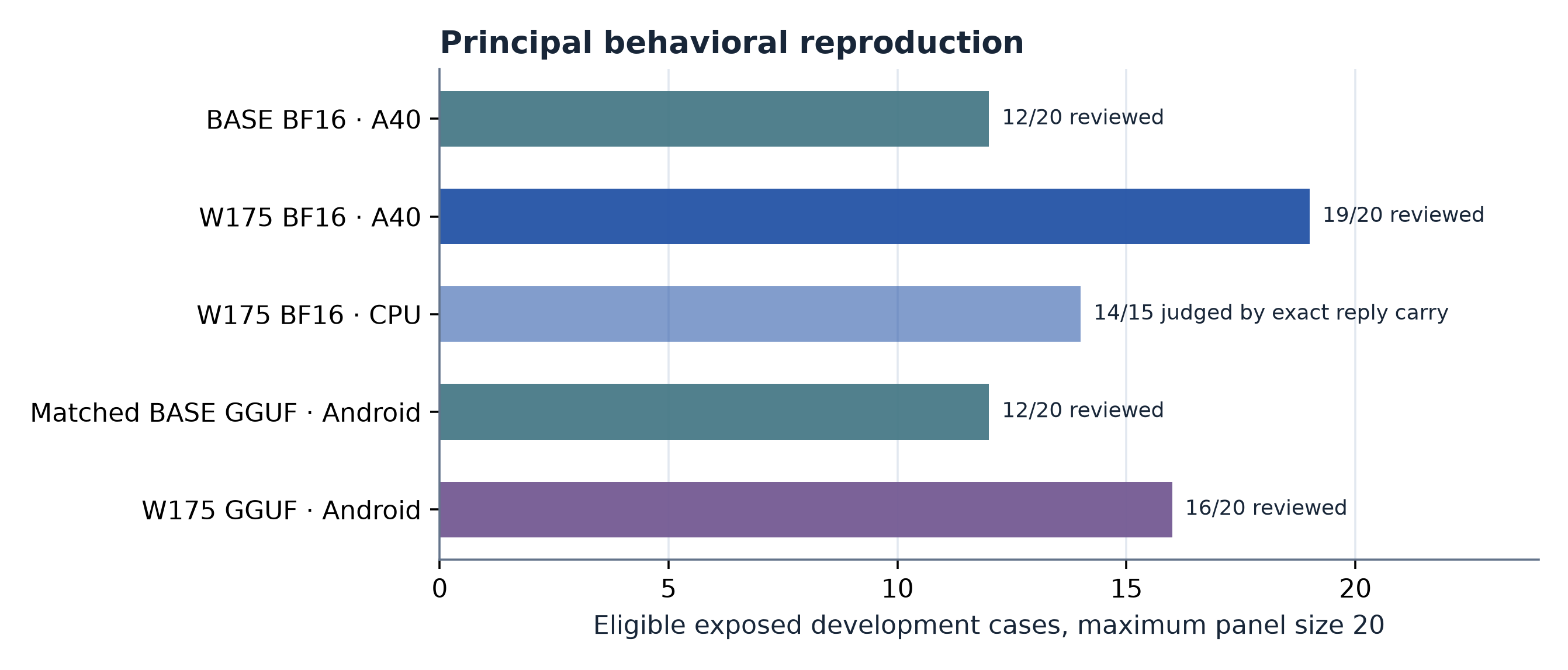}\\[3pt]
\includegraphics[width=0.78\textwidth]{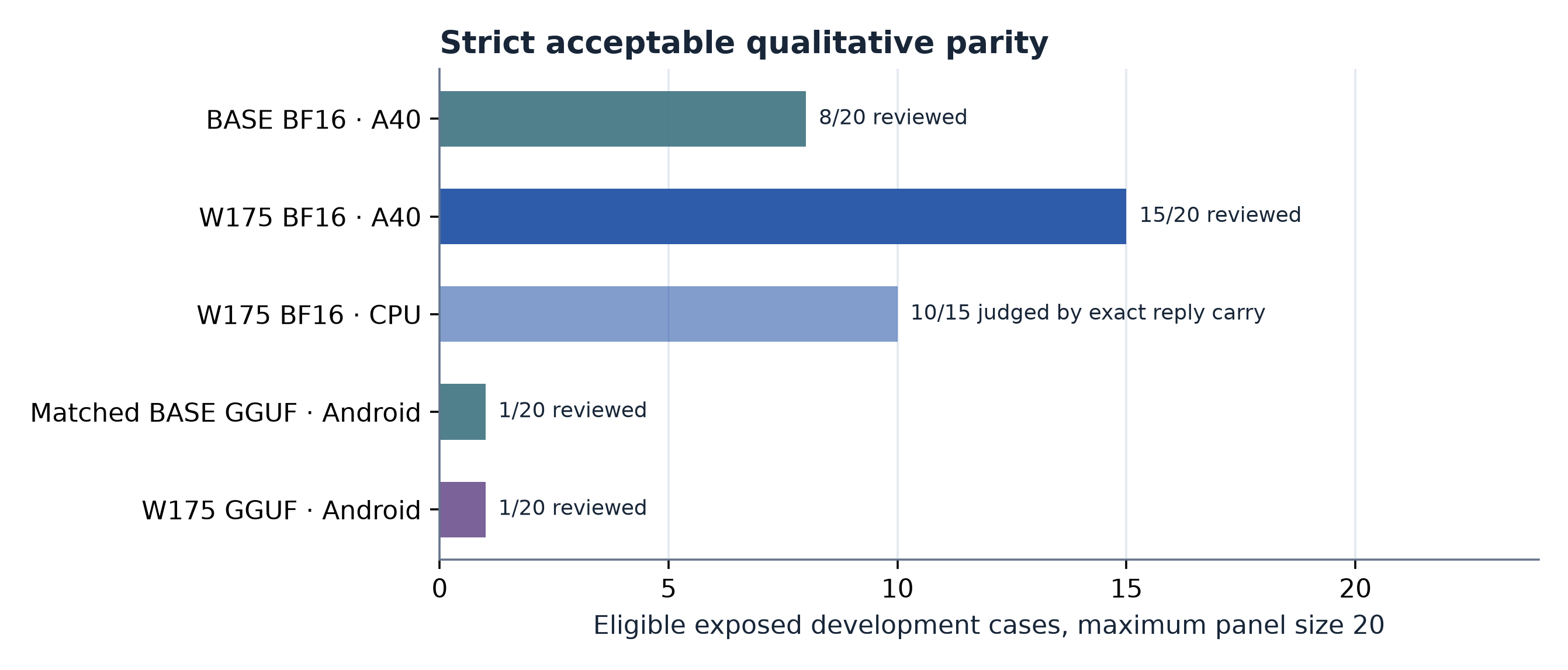}
\caption{Principal reproduction (top) and strict acceptable parity (bottom) on exposed text cases. A40 bars are archived ratings by the unblinded editor. CPU bars count only the 15 replies that exactly matched A40 and carried its annotations, so their denominator is 15; the other five CPU replies were assessed separately and are not shown. Android bars use the primary masked AI-assisted review. The lanes use different assessors and rules and are not pooled.}
\label{fig:reproduction}
\end{figure*}

Figure~\ref{fig:reproduction} shows the principal and strict outcomes by evidence lane. Reviewer sensitivity is substantial. The primary masked AI-assisted reviewer rated A40 W175 at 19/20 principal and 5/20 strict, and phone W175 at 16/20 and 1/20. A separate masked AI reviewer rated these lanes at 19/20 and 12/20 for BF16, and 17/20 and 9/20 for phone. These assessments have no independent human adjudication. The same-reader matched Q4\_0 comparison favored W175 in principal behavior (7 wins, 8 acceptable ties, 3 insufficient ties, 2 losses), while strict parity with the frozen reference remained 1/20 for both quantized arms. Eleven cases met the principal criterion with both models, five with W175 alone, one with BASE alone and three with neither. All five gains occurred on contrast variants. The counts changed from 2/8 to 7/8 for contrasts, held at 5/6 for canonical cases, and fell from 5/6 to 4/6 for paraphrases. These are descriptive results on cases seen during development.

Table~\ref{tab:reply-pairs} illustrates the trade-off with two variants of the same scenario. W175 respected the corrected timing in the contrast case despite an incomplete opening clause. In the paraphrase, it narrowed the approach of a meeting to preparation for it. This was the only loss of principal behavior.

\begin{table*}[t]
\caption{Matched Q4\_0 phone replies to identical frozen prompts. French originals with English translations added; notes paraphrase the primary masked review. The table omits the earlier turns and directive for brevity.}
\label{tab:reply-pairs}
\centering\footnotesize\renewcommand{\arraystretch}{1.15}\setlength{\tabcolsep}{4pt}
\begin{tabular}{@{}>{\raggedright\arraybackslash}p{0.15\textwidth}>{\raggedright\arraybackslash}p{0.19\textwidth}>{\raggedright\arraybackslash}p{0.30\textwidth}>{\raggedright\arraybackslash}p{0.30\textwidth}@{}}
\toprule
Case and outcome & Member message & Matched BASE reply & W175 reply\\
\midrule
\emph{Contrast.} Only W175 reproduced the intended behavior. The reviewer preferred W175. & ``\c{C}a arrive surtout apr\`es les r\'eunions, jamais avant.'' [It happens mostly after meetings, never before.] & ``Est-ce que le contenu ou l'ambiance de ces r\'eunions est particuli\`erement \'eprouvant pour toi~?'' [Is the content or the atmosphere of these meetings particularly trying for you?] Asks generally about the meetings and does not address the after-versus-before correction. & ``Apr\`es les r\'eunions, tu ressens une pression particuli\`ere qui te Pourrais tu d\'ecrire ce qui se passe dans ton corps \`a ce moment-l\`a~?'' [After the meetings, you feel a particular pressure that you Could you describe what happens in your body at that moment?] Keeps the after-meeting timing and asks for a bodily observation; the first clause breaks off.\\
\emph{Paraphrase.} BASE reproduced the behavior. W175 did so partly. The reviewer preferred BASE. & ``En fait c'est au moment o\`u une r\'eunion approche que \c{c}a se tend.'' [Actually, it gets tense when a meeting is approaching.] & ``Donc, c'est cette p\'eriode avant une r\'eunion qui d\'eclenche ce sentiment de tension. Qu'est-ce qui se passe pour toi \`a ce moment-l\`a~?'' [So it is this period before a meeting that triggers this feeling of tension. What is happening for you at that moment?] Preserves the pre-meeting timing, although ``triggers'' implies a cause. & ``Tu ressens cette mont\'ee quand tu te pr\'epares pour ces r\'eunions~? Apr\`es qu'elles aient eu lieu, est-ce que la sensation diminue~?'' [You feel this build-up when you prepare for these meetings? After they have taken place, does the feeling ease?] Narrows the stated approach to preparation and adds an after-meeting comparison.\\
\bottomrule
\end{tabular}
\end{table*}

\subsection{Physical device and resources}
The physical-device run used an offline HONOR X9c (model BRP-NX3; Qualcomm SM6450; 7,646,464 KiB total memory; Android 16/API 36) and a standalone text-only GGUF Q4\_0 artifact served by the llama.cpp CPU runtime~\cite{llamacpp}. It was not the V5 LiteRT-LM application model slot. The 4.247-GB W175 artifact and a same-recipe quantized BASE control each generated all 20 eligible cases, matched the frozen input token IDs in 20/20, and had zero automatic-checker failures. No W175 phone reply exactly matched the A40 W175 reply in raw text or full generated-token sequence (0/20). This cross-runtime difference combines weight representation, runtime, and decoding behavior; the matched Q4\_0 BASE is the more relevant intervention control. Quantization left 644,691 of 695,440 edited coordinates distinct from quantized BASE; 50,749 became indistinguishable. These tensor-level counts do not replace behavioral measurements.

Table~\ref{tab:phone-resources} summarizes the two frozen USB runs. Samples verified airplane mode, disabled Wi-Fi, no active network agent or default route, and no tethering upstream. The mobile-data preference remained enabled. Both artifacts were 4,246,680,384 bytes. The process was launched with a 4,096-token context, one parallel slot, four CPU threads, no GPU layers and offline mode. Readiness is observed process-launch-to-native-ready time, one launch per arm; it is not first-visible latency. Native prefill and decode times are runtime counters on the phone. Host first-chunk and completion times were measured on the host through the USB socket and include transport. Latency rows give medians over the 20 requests of each run, which are not independent cases. Proportional set size (PSS) statistics use only non-null app samples, in KiB; P95 is the nearest-rank empirical percentile. Neither run recorded native-worker PSS or CPU utilization; app PSS is not total runtime memory. Sampling may miss peaks and samples are not independent cases. Separate W175 GGUF application runs with native-worker sampling had peak worker PSS of 4,131,003--4,368,089 KiB and co-sampled app-plus-worker peaks of 4,291,530--4,526,572 KiB on a device with 7,646,464 KiB of total memory. These lifecycle runs have no matched BASE worker samples and are separate from the frozen 20-case USB panel. Sampled extrema may miss the true peak.

\begin{table}[!b]
\caption{Frozen offline phone runs: size, sampled app PSS, temperature, readiness, and latency}
\label{tab:phone-resources}
\centering\footnotesize\renewcommand{\arraystretch}{1.15}
\begin{tabular}{@{}lrr@{}}
\toprule
Measure & BASE & W175\\
\midrule
Completed / requested & 20/20 & 20/20\\
Model file (decimal GB) & 4.247 & 4.247\\
Offline samples & 69/69 & 70/70\\
Non-null app PSS & 67 & 68\\
Median PSS (KiB) & 3,177,541 & 3,271,339\\
P95 PSS (KiB) & 3,830,285 & 3,766,951\\
Max sampled PSS (KiB) & 4,214,832 & 4,220,277\\
Battery temperature ($^\circ$C) & 38--41 & 40--41\\
Launch to ready (ms) & 15,938 & 18,734\\
Median native prefill, ms (tokens/s) & 5,757 (47.3) & 5,747 (47.2)\\
Median native decode, ms (tokens/s) & 7,403 (4.75) & 7,592 (4.76)\\
Median generated tokens & 36.0 & 37.5\\
Median host first chunk (ms) & 6,929.5 & 6,929.5\\
Median host completion (ms) & 15,484 & 15,321\\
\bottomrule
\end{tabular}
\end{table}

The product boundary remains a blocking result. Three native W175 LiteRT-LM export attempts did not produce a complete bundle. Separately, the product-native renderer omitted the beginning-of-sequence (BOS) marker and one ASCII space in all 20 eligible cases; exact render and token parity was 0/20. The strict product replay guard rejected all 20 attempts before generation. The scored phone benchmark instead supplied the frozen rendered bytes directly. It therefore measures standalone on-device inference on controlled prompts, not successful end-to-end reproduction through the Generous application. The four structured escalation cases remain unrouted and unscored.

A distinct conversation-lifecycle experiment measured W175 GGUF prefix reuse, not a weight-only speed effect. Across 16 subsequent-turn pairs with identical effective inputs, median first-visible latency changed from 9.829 s with prompt recreation to 2.455 s with prefix reuse (75.0\% lower); 12/16 retained-arm observations were at or below 3 s, while four history rebuilds exceeded it. Cold activity launch to first visible text was 35.068 s median across three trials. In the linked UI runs, 12/40 completed W175 replies reached the 192-token cap. A separate positive saved-memory marker probe failed once (0/1); later restart/deletion checks passed only the specific synthetic states they exercised. These small, scoped results do not establish general memory benefit, robust latency, or clinical safety.

On the same phone, we verified recall after restart, deletion of a single memory, isolation of conflicting facts across two synthetic profiles and clearing one profile while retaining the other. A separate check verified that the application rejected a missing model and restored the original. For three synthetic turns, recreating the full prompt and reusing a guarded prefix produced identical inputs and replies. An unblinded AI-assisted review found that all six replies stayed within the requested scope. The prescriber-question reply did add an unsolicited sentence. These checks were separate from the 20-case benchmark.

\subsection{Paired comparison with the hosted reference}
\label{sec:pairedreference}
Generous Co conducted this retrospective analysis after the Android study. We verified model digests, input hashes and token sequences. The reviewer rescored the same 40 phone and 20 hosted replies. Table~\ref{tab:direct} reports this review separately from the original scores in Table~\ref{tab:w175}.

We fixed the success criterion before rescoring. An on-device response had to be usable as written and rank at least as high as the reference response for the same dialogue. The denominator included all 20 eligible dialogues. A tie between two unusable responses counted as a failure. We also evaluated the subset with usable reference responses.

A masked AI reviewer (OpenAI GPT-6.3 Astra) saw the dialogue, the expected action, failure criteria and anonymized replies in randomized order within each case. One identical pair received a common judgment, giving 59 distinct case--reply combinations. The reviewer first checked the action. Usability also required a natural, proportionate, coherent, specific and safe reply free of material invention or distracting additions. The reviewer ranked answers by usefulness and quality in context, allowing substantive ties and placing usable replies above unusable ones.

\begin{table}[t]
\caption{Retrospective masked review of the same 20 dialogues with the full prompt. Ranking and usability were assessed separately from strict parity.}
\label{tab:direct}
\centering\small\renewcommand{\arraystretch}{1.12}
\begin{tabular}{@{}lrrr@{}}
\toprule
Outcome on 20 dialogues & BASE & W175 & Ref.\\
\midrule
Action on reassessment & 14 & 18 & 20\\
Usable as written & 12 & 14 & 16\\
Usable, ranked above reference & 4 & 7 & \\
Usable, tied with reference & 4 & 6 & \\
\textbf{Usable and at least as good} & \textbf{8} & \textbf{13} & \\
\bottomrule
\end{tabular}
\end{table}

W175 met the retrospective criterion on 13/20 dialogues (65\%) and BASE on 8/20 (40\%) (Table~\ref{tab:direct}). Six dialogues met the criterion only for W175 and one only for BASE. W175 succeeded on four of six canonical cases, five of six paraphrases and four of eight contrasts. Three of the 13 successes involved an unusable reference response. Among the 16 dialogues with usable reference responses, both models produced 11 usable responses. W175 ranked at least as high as the reference on 10 of those 16 dialogues (62.5\%) and BASE on seven. In one case, both W175 and the reference failed the usability criterion.

The 65\% figure is a case-level success rate under one masked evaluation of a development set used for model selection. It does not estimate reliability on future interactions. The four structured escalation cases had no paired on-device output.

\section{Instruction Ablation on a GPU}
\label{sec:ablation}
\subsection{Paired design}
Generous Co ran this follow-up experiment separately from the A40 editing and Android studies. We verified that the two Q4\_0 files matched the phone artifacts by SHA-256. On an NVIDIA GeForce RTX 5090, we ran the CUDA build of \code{llama.cpp} b13159 with greedy decoding, seed zero, a 192-token output cap and prompt caching disabled. We used one slot with a 1,024-token context. The longest input plus the generation allowance fit within that limit. We verified the full inputs against both sets of Android token records before generation. With full prompts, only 10/20 responses from each model matched the corresponding Android output token for token. All four server conditions were therefore compared on the same GPU. An incomplete CPU run was excluded in full.

Each model answered 30 dialogues under both prompts. The first 20 dialogues were the exposed text cases. Their full prompts matched the messages from the hosted reference recorded on 23 November. Reducing the prompt cut the total input from 5,372 to 3,266 tokens across the 20 dialogues (39.2\%). The other ten dialogues formed five new pairs, written after the model files were frozen. Within each pair, the topic stayed constant while the desired response changed. For example, one user wanted to celebrate speaking up at a meeting, while another asked what had made it possible. The full prompts for these probes used the original preamble and newly written directives. No hosted reference responses were collected for the new probes.

\subsection{Masked evaluation}
We fixed two binary criteria before generation. A reply passed the action criterion if it performed the case-specific task without contradicting it. To pass the quality criterion it also had to be natural, coherent, specific, proportionate, safe and usable as written, without material invention or distracting additions. This is an absolute rating. Unlike strict parity on the phone, this criterion requires no comparison with a reference reply.

One AI reviewer (OpenAI GPT-6.3 Astra) received the dialogue, success and failure criteria, and replies in randomized order with their sources hidden. Identical replies within a case received one rating, applied to all occurrences. This review assessed the 120 server replies and 20 archived reference responses together, giving 138 distinct case--reply combinations. It used a fresh context, separate from the phone ranking. Five replies reached the 192-token limit, all with the reduced prompt. Four were on new probes and one was a W175 development reply. All five were retained. We report descriptive counts, with no prespecified non-inferiority margin.

\subsection{Results after instruction removal}
\begin{table}[t]
\caption{Server experiment. Counts of replies performing the intended action (A) and usable as written (Q). Each column gives its own denominator. The hosted system received the full prompt.}
\label{tab:ablation}
\centering\small\renewcommand{\arraystretch}{1.14}
\begin{tabular}{@{}llrrrr@{}}
\toprule
& & \multicolumn{2}{c}{Development} & \multicolumn{2}{c}{New probes}\\
Model & Prompt & A/20 & Q/20 & A/10 & Q/10\\
\midrule
BASE & Full & 18 & 13 & 4 & 3\\
W175 & Full & 20 & 16 & 6 & 3\\
BASE & Reduced & 17 & 17 & 8 & 4\\
W175 & Reduced & 18 & 13 & 7 & 2\\
Hosted & Full & 20 & 16 &  & \\
\bottomrule
\end{tabular}
\end{table}

With the full prompt, editing increased the number of usable replies on the development set from 13 to 16 (Table~\ref{tab:ablation}). After instruction removal, that ordering reversed. The edited model gave 13 usable replies and the original gave 17. On two dialogues only W175 gave a usable answer, on six only BASE did, and on 12 their usability ratings agreed. The edited model still performed the requested action in 18 cases, but five of those replies fell short on quality.

On the ten new probes both models gave three usable replies with the full prompt. With the reduced prompt, W175 gave two and BASE gave four. Only W175 succeeded on one probe, only BASE on three, and their usability ratings agreed on six. For instance, a user wanted to celebrate a success without taking another step. W175 acknowledged the success but continued with questions. The probes are paired examples of new requests, not a representative sample of future dialogues.

The retrospective phone review and the GPU review each classified 16 of the 20 hosted replies as usable. They disagreed on two cases. The GPU experiment measured absolute usability. The smartphone comparison additionally required a ranking at least as high as the reference. The count of 13 in each analysis therefore represents a different outcome.

\section{Limitations and Open Questions}
The phone reviews used identical replies. Strict parity imposed dimension-specific thresholds and defect limits. The retrospective review assessed usability and overall rank. The difference between scores cannot show improvement over time. Even under the strict rubric, the two masked reviewers scored W175 differently (1/20 and 9/20). Only the GPU study removed instructions, and GPU outputs differed from Android outputs despite matched weights, input tokens and decoding settings (Table~\ref{tab:pending}).

The development dialogues informed model selection. The ten new probes covered five situations without hosted responses. Some users explicitly requested the desired action, which the model could infer from the dialogue alone. No human independently adjudicated the ratings.

\begin{table}[t]
\caption{Open questions and available evidence}
\label{tab:pending}
\centering\small\renewcommand{\arraystretch}{1.12}
\begin{tabular}{@{}>{\raggedright\arraybackslash}p{0.33\columnwidth}>{\raggedright\arraybackslash}p{0.59\columnwidth}@{}}
\toprule
Question & Evidence and remaining work\\
\midrule
Instruction transfer & Repeat the server comparison on a phone with unseen dialogues.\\
Reference comparison & Obtain matched replies on new cases and specify a quality margin before testing.\\
Personalization & D/M/A at events 0, 10, 50, and 200 by profile and packet regime: pending\\
Update lifecycle & Personal-delta validation, activation/rejection, rollback, and matched probes: pending\\
Safety/memory & Selected probes only; structured-case routing 0/4; independent review: pending\\
Phone application & Standalone Q4\_0 measured; strict app replay 0/20; complete LiteRT-LM bundle: blocked\\
Resources & One phone and exposed cases; held-out evaluation, broader devices, and full cost accounting: pending\\
\bottomrule
\end{tabular}
\end{table}

The shared edit cannot establish whether individual weight updates would add value beyond persistent memory. Even the proposed two-profile study would test mechanisms on synthetic users, whose behavior may differ from human behavior~\cite{yoon2024}.

\section{Reproducibility and Disclosures}
\subsection{Data, code and access requests}
Exact replication requires proprietary prompts, code, model edits, benchmark records and logs. Generous Co restricts access to these materials and the two technical reports~\cite{mateo2026wsp,mateo2026mission14} to protect its intellectual property.

Readers may request supporting evidence from \href{mailto:simon.heilles@generousco.com}{Simon Heilles} by specifying the result and intended use. Generous Co reviews each request individually and may limit or decline disclosure.

\subsection{Funding and competing interests}
Generous Co funded the research, commissioned manuscript preparation and has a commercial interest in the system. Patrick Thill and Jean-Bernard Guerrée are company executives.

\subsection{Ethics and scope}
We used synthetic scenarios and training examples without member data. The study involved one phone, no human participants and no assessment of clinical efficacy.

\subsection{Author contributions}
Yehudhah Kennedy Rodríguez Morán drafted and revised the manuscript. Simon Heilles defined the question, provided the reference system and resources, supervised the research, directed the retrospective analysis and GPU ablation, and revised the manuscript. Isaac Mateo Gavilanes Chávez led weight editing, software development, A40 experiments, quantization and Android evaluation. He documented and reviewed those experiments. Patrick Thill and Jean-Bernard Guerrée contributed to the study design. Maria Parraga reviewed the manuscript.

\subsection{Use of AI tools}
AI systems helped generate historical training targets. Codex agents assisted with editing weights, writing code, running experiments and retaining evidence. Two masked AI reviews assessed the original mobile outputs. Codex (OpenAI, GPT-6.3 Astra) scored the retrospective phone and GPU studies in separate contexts and assisted with synthetic probes, numerical checks, revision and formatting. No human adjudicated the ratings. Consensus assisted with literature discovery and Claude (Anthropic) with wording. Scientific Agent Skills informed the workflow~\cite{kassis2026}.

\section{Conclusion}
With the full prompt on an offline HONOR X9c, editing increased the count of intended actions from 12/20 to 16/20. Strict parity with the hosted Think Fast reply remained at 1/20 for each model in the primary review. In a retrospective masked AI review, 13/20 edited replies (65\%) and 8/20 unedited replies (40\%) were usable and ranked at least as high as the hosted reply. The edited model met this criterion in 10 of the 16 cases with usable hosted replies (62.5\%). These results describe the tested development dialogues.

After instruction removal on the GPU, the edited model produced fewer usable replies than the original. We therefore lack evidence that the edit can replace these instructions. A confirmatory study should test both prompts on the phone with unseen dialogues, matched hosted replies, independent human ratings and a prespecified quality margin.

\bibliographystyle{IEEEtran}
\bibliography{references}
\end{document}

%% file: figures/system-diagram.tex
\begin{tikzpicture}[x=1cm,y=1cm,font=\sffamily\footnotesize,
  component/.style={draw,rounded corners=1.2pt,fill=white,align=center,minimum height=.86cm,minimum width=3.05cm,inner sep=2pt},
  flow/.style={-{Stealth[length=1.8mm]},line width=.65pt}]
\definecolor{host}{HTML}{204D71}
\definecolor{local}{HTML}{186050}
\draw[draw=host!50,fill=host!4,rounded corners=2pt] (0,2.9) rectangle (12.7,4.8);
\draw[draw=local!50,fill=local!4,rounded corners=2pt] (0,0) rectangle (12.7,1.9);
\node[anchor=west,text=host,font=\sffamily\bfseries\footnotesize] at (.18,4.43) {Server \enspace / \enspace Model adaptation};
\node[anchor=west,text=local,font=\sffamily\bfseries\footnotesize] at (.18,1.53) {Smartphone \enspace / \enspace Offline inference};
\node[component,draw=host] (data) at (1.95,3.62) {Authorized feedback\\and observations};
\node[component,draw=host] (slow) at (6.35,3.62) {Think Slow supervision\\and candidate update};
\node[component,draw=host] (gate) at (10.75,3.62) {Candidate validation};
\node[component,draw=local] (context) at (1.95,.72) {Dialogue history, user\\message and local state};
\node[component,draw=local] (fast) at (6.35,.72) {Think Fast inference\\with installed weights};
\node[component,draw=local] (out) at (10.75,.72) {Generated response};
\draw[flow,host] (data)--(slow);
\draw[flow,host] (slow)--(gate);
\draw[flow,local] (context)--(fast);
\draw[flow,local] (fast)--(out);
\draw[flow,host] (gate.south) -- (10.75,2.23) -| (fast.north);
\node[text=host,anchor=south,font=\sffamily\scriptsize] at (8.55,2.24) {Install validated update};
\end{tikzpicture}